\documentclass[journal]{IEEEtran}

\usepackage[cmex10]{amsmath}
\usepackage{amssymb}
\usepackage{graphicx}
\usepackage{microtype}
\usepackage{cite}
\usepackage{array}
\usepackage{booktabs}
\usepackage{url}
\usepackage[caption=false,font=footnotesize]{subfig}
\usepackage{xcolor}
\definecolor{CitationGreen}{HTML}{086550}
\definecolor{CrossRefRed}{HTML}{99352E}
\usepackage[colorlinks=true,linkcolor=CrossRefRed,citecolor=CitationGreen,urlcolor=blue]{hyperref}
\newcommand{\FigRef}[2][]{Fig.~\ref{#2}#1}
\newcommand{\TabRef}[1]{Table~\ref{#1}}

\begin{document}

\title{SFI-YOLO: Shallow Feature Injection for Detecting Closely Spaced Objects in Remote Sensing Imagery}

\author{Muyang Li%
\thanks{The Supercomputing Center of Wuhan University provided the computing resources for this work.}%
\thanks{Muyang Li is with the School of Remote Sensing and Information Engineering, Wuhan University, Wuhan 430079, China (e-mail: 2024302131006@whu.edu.cn).}%
}

\maketitle

\begin{abstract}
Detecting closely spaced objects in remote sensing images requires resolving the narrow gaps between adjacent instances. Adding a detection head at stride~4 typically changes both the spatial detail available to the detector and the density of its prediction grid, obscuring the contribution of each. We propose SFI-YOLO, a detector based on YOLOv10n that allows the original heads to use shallow features independently of the additional head. Shallow feature injection (SFI) fuses backbone and neck features at stride~4 and returns the result to the neck at stride~8 through a residual connection. A high-resolution detection layer (HRDL) predicts directly from the same fused map before downsampling. On VisDrone test-dev, SFI alone improves mean average precision (mAP$_{50:95}$) by 1.05 percentage points, and HRDL adds 0.66 points. Relative to YOLOv10n, SFI-YOLO gains 4.42 points on RS-STOD validation and 1.71 points on VisDrone test-dev, with larger gains for neighboring objects than for isolated ones on both datasets.
\end{abstract}


\section{Introduction}
\IEEEPARstart{V}{ehicles} in a parking lot and ships along a quay often have similar outlines and lie only a few pixels apart in remote sensing images~\cite{bai2025rsstod}. In satellite and unmanned aerial vehicle (UAV) imagery, a narrow strip of background may be the clearest indication of where one object ends and the next begins. Losing this detail can cause the detector to miss an object or extend a box into its neighbor. The latter error can invalidate an otherwise correct detection at a strict overlap threshold. Preserving spatial detail is therefore a central concern in remote sensing object detection~\cite{jia2026efaf,wang2026geosag,tang2026rarm,liu2026dpsh,sun2025sodyolov10}.

Two aspects of a detector affect how it resolves adjacent instances. First, repeated downsampling can weaken the boundary cues that shallow backbone features retain~\cite{lin2017fpn,wang2026geosag,xiao2025fbrt}. Second, the prediction grid determines where the detector evaluates candidate boxes. Two nearby centers can fall in the same grid cell at stride~8. Reducing the stride to~4 doubles the sampling density along each axis and provides four times as many prediction locations. Yet upsampling a coarse map by interpolation cannot recover image detail lost earlier in the backbone.

A common response is to add a detection branch at stride~4~\cite{zhu2021tph,jia2026efaf,tang2026rarm,zhang2026msia,cai2026slyolo}. The Ultralytics P2 configuration~\cite{jocher2023yolov8}, for example, fuses an upsampled neck feature with a shallow backbone feature and predicts on the resulting grid. In the MSIA-YOLO study~\cite{zhang2026msia}, adding a P2 branch to YOLO11n raised mean average precision (mAP$_{50:95}$) from 19.4\% to 21.5\% on VisDrone~\cite{zhu2022visdrone}. Such comparisons establish the value of the complete branch but leave a practical question unanswered. How much do shallow features improve detection on the original grids, and what does a finer grid add once those features are available?

Several approaches improve the representation used for detection. LR-FPN~\cite{li2024lrfpn} extracts position and saliency cues from shallow features and distributes them across pyramid levels. Weng et al.~\cite{weng2024frequency} combine selected frequency components across channels to enhance features for aerial detection. Other detectors use semantic gating or channel splitting to integrate information across depths~\cite{wang2026geosag,liu2026dpsh}. FBRT-YOLO~\cite{xiao2025fbrt} returns fine spatial features to the neck and predicts at strides~8 and~16. These designs suggest that the choice of features and the choice of prediction stride can be studied separately. A second question concerns object spacing. Do the gains concentrate among neighboring objects? Overall mAP cannot distinguish an improvement on closely spaced instances from one on isolated objects.

\begin{figure*}[t]
  \centering
  \includegraphics[width=\linewidth]{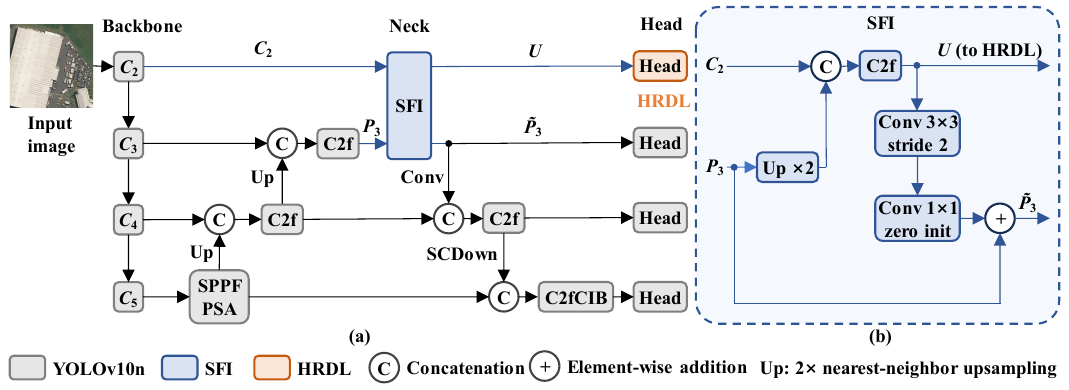}
  \caption{SFI-YOLO. (a) SFI (blue) supplies the original YOLOv10n heads~\cite{wang2024yolov10} (gray) with shallow features. HRDL (orange) predicts from $U$ at stride~4. The other heads operate at strides~8, 16, and~32. (b) SFI fuses $C_2$ with upsampled $P_3$. A $3\times3$ convolution at stride~2 and a $1\times1$ projection initialized to zero map $U$ back to the shape of $P_3$ for residual addition. C2f denotes a cross-stage partial bottleneck with two convolutions, SPPF fast spatial pyramid pooling, PSA partial self-attention, SCDown spatial and channel decoupled downsampling, and C2fCIB a C2f block with compact inverted blocks.}
  \label{fig:framework}
\end{figure*}

We address both questions with SFI-YOLO, a modification of YOLOv10n~\cite{wang2024yolov10} that gives a single fused feature map two uses. Shallow feature injection (SFI) combines the backbone feature at stride~4 with the upsampled neck feature at stride~8. It projects the fused map back into the neck so that the original three heads receive shallow information on their existing grids. The high-resolution detection layer (HRDL) uses the same map directly at stride~4 (\FigRef{fig:framework}). Removing HRDL leaves the injection path intact. Conversely, disabling the return path allows us to vary the input to the additional head while keeping its prediction stride fixed. To assess which objects benefit, we measure the gap to the closest annotated box relative to the size of each object and repeat the analysis on small objects alone. Our contributions are threefold.
\begin{itemize}
    \item We introduce a residual path that supplies shallow features to all three YOLOv10n heads without changing their prediction strides. The optional fourth head shares the fusion block with this path.

    \item We compare two ways to improve YOLOv10n on VisDrone. Injecting shallow features into the original neck yields 0.49 points higher mAP$_{50:95}$ and costs 3.87 fewer GFLOPs than adding a head fed only by upsampled neck features.

    \item We group objects by their distance to the nearest box relative to their size (Section~\ref{sec:spacing}). The mAP gain over YOLOv10n is larger for neighboring objects on both datasets, even among small objects.
\end{itemize}

\section{Proposed Method}\label{sec:method}
\subsection{Overall Framework}
For an image of height $H$ and width $W$, the YOLOv10n backbone~\cite{wang2024yolov10} extracts features $C_i\in\mathbb{R}^{c_i\times H/2^i\times W/2^i}$ for $i=2,\ldots,5$, where $c_i$ is the channel count. The neck follows a path aggregation network (PAN)~\cite{liu2018panet}. Its top-down path combines features across scales to form $P_3$ at stride~8. The bottom-up path then constructs $P_4$ and $P_5$ at strides~16 and~32. The three heads predict from $P_3$, $P_4$, and $P_5$. The finest backbone map, $C_2$, reaches these heads only through deeper stages of the backbone.

We use $P_3$ as the entry point for $C_2$ because it feeds both the finest original head and the two coarser levels. As shown in \FigRef[(a)]{fig:framework}, SFI constructs a feature map $U$ at stride~4 and updates $P_3$ to $\tilde{P}_3$ (Section~\ref{sec:sfi}). The original neck then builds $P_4$ and $P_5$ from $\tilde{P}_3$. HRDL reads $U$ directly (Section~\ref{sec:hrdl}). Both routes use the same backbone, and adding HRDL requires no further feature fusion.

\subsection{Shallow Feature Injection}\label{sec:sfi}
The backbone feature $C_2$ samples the image twice as densely along each axis as $P_3\in\mathbb{R}^{c\times H/8\times W/8}$. To retain this resolution during fusion, we first upsample the contextual feature $P_3$ to the size of $C_2$ (\FigRef[(b)]{fig:framework}). We then concatenate the two maps and mix their channels,
\begin{equation}
U = \mathrm{C2f}\big(\big[\mathrm{Up}(P_3),\, C_2\big]\big),
\label{eq:u}
\end{equation}
where $\mathrm{Up}$ denotes nearest neighbor upsampling by a factor of two, brackets denote channel concatenation, and $\mathrm{C2f}$ is the feature fusion block from YOLOv8~\cite{jocher2023yolov8}. The resulting $U\in\mathbb{R}^{c\times H/4\times W/4}$ retains the spatial dimensions of $C_2$ and the channel count of $P_3$.

To supply the fused information to the original heads, we downsample $U$ and add a learned residual to $P_3$,
\begin{equation}
\tilde{P}_3 = P_3 + \phi\big(\mathrm{Conv}^{s=2}_{3\times3}(U)\big),
\label{eq:inject}
\end{equation}
where $\mathrm{Conv}^{s=2}_{3\times3}$ is a YOLOv10n convolution block with stride~2 and $c$ output channels. The projection $\phi$ uses a $1\times1$ convolution with $c$ input and output channels and a bias. No normalization or activation follows this projection. The addition in \eqref{eq:inject} preserves the dimensions of $P_3$, so the pretrained neck can process $\tilde{P}_3$ without modification.

Following the zero convolution in ControlNet~\cite{zhang2023controlnet}, we initialize the weights and bias of $\phi$ to zero. Consequently, $\tilde{P}_3=P_3$ at initialization, and all three original heads receive their pretrained inputs. This initialization leaves the direct path from $U$ to HRDL active.

\begin{table*}[t]
\centering
\caption{Detection Performance and Inference Cost on RS-STOD Validation and VisDrone Test-Dev}
\label{tab:main}
\footnotesize
\setlength{\tabcolsep}{3.2pt}
\begin{tabular*}{\linewidth}{@{\extracolsep{\fill}}lcccccccccc@{}}
\toprule
 & Params & GFLOPs & \multicolumn{4}{c}{RS-STOD} & \multicolumn{4}{c}{VisDrone} \\
\cmidrule(lr){4-7}\cmidrule(lr){8-11}
Method & (M) & & P & R & mAP$_{50}$ & mAP$_{50:95}$ & P & R & mAP$_{50}$ & mAP$_{50:95}$ \\
\midrule
YOLOv10n~\cite{wang2024yolov10} & 2.27 & 6.60 & 75.21$\pm$0.25 & 70.09$\pm$1.08 & 73.39$\pm$0.34 & 45.67$\pm$0.17 & 38.72$\pm$0.85 & 29.45$\pm$0.22 & 27.02$\pm$0.20 & 15.01$\pm$0.12 \\
YOLO11n~\cite{jocher2024yolo11} & 2.58 & 6.38 & \textbf{78.51$\pm$1.19} & 72.72$\pm$0.27 & 75.82$\pm$0.87 & 47.12$\pm$0.41 & 40.04$\pm$0.40 & 29.89$\pm$0.41 & 26.47$\pm$0.18 & 14.67$\pm$0.09 \\
YOLO26n~\cite{jocher2026yolo26} & 2.38 & 5.32 & 77.93$\pm$1.17 & 72.24$\pm$0.61 & 75.35$\pm$0.54 & 46.71$\pm$0.24 & 39.18$\pm$0.26 & 30.49$\pm$0.33 & 26.48$\pm$0.29 & 14.52$\pm$0.19 \\
FBRT-YOLO-N~\cite{xiao2025fbrt} & 0.85 & 6.65 & 78.28$\pm$1.13 & 72.87$\pm$0.89 & 76.71$\pm$0.70 & 49.70$\pm$0.65 & 39.32$\pm$0.44 & 29.31$\pm$0.07 & 27.36$\pm$0.24 & 15.59$\pm$0.18 \\
SFI-YOLO (ours) & 2.43 & 13.19 & 76.58$\pm$0.23 & \textbf{73.44$\pm$0.78} & \textbf{76.72$\pm$0.28} & \textbf{50.09$\pm$0.18} & \textbf{40.69$\pm$0.51} & \textbf{32.07$\pm$0.53} & \textbf{29.73$\pm$0.20} & \textbf{16.72$\pm$0.06} \\
\bottomrule
\end{tabular*}

\end{table*}

\subsection{High-Resolution Detection Layer}\label{sec:hrdl}
SFI alone supplies new features at the original prediction locations. Its finest grid still has $H/8\times W/8$ locations. HRDL places a fourth head $\mathcal{D}_2$ on $U$ before the downsampling in \eqref{eq:inject}. The new head therefore evaluates $H/4\times W/4$ locations while sharing the computation in \eqref{eq:u} with SFI. Combining predictions from all four heads gives
\begin{equation}
\hat{Y} = \mathcal{D}_2(U) \cup \mathcal{D}_3(\tilde{P}_3) \cup \mathcal{D}_4(P_4) \cup \mathcal{D}_5(P_5),
\label{eq:det}
\end{equation}
where $\mathcal{D}_i$ denotes the head at stride $2^i$. All four heads in \eqref{eq:det} use the one-to-many and one-to-one branches of YOLOv10n~\cite{wang2024yolov10} during training. We retain its loss function and label assignment rules. At inference, only the one-to-one branches contribute predictions, preserving inference without nonmaximum suppression.

\subsection{Comparison With Existing Fusion Paths}\label{sec:prior}
The Ultralytics P2 configuration~\cite{jocher2023yolov8} also predicts from a fused map at stride~4. It downsamples this map, concatenates it with $P_3$, and processes the result with another C2f block. FBRT-YOLO~\cite{xiao2025fbrt} uses a similar return path and predicts at strides~8 and~16. LR-FPN~\cite{li2024lrfpn} instead injects shallow positional information at multiple pyramid levels. In SFI-YOLO, a single addition at stride~8 distributes the fused information through the existing neck. The return path in \eqref{eq:inject} and the head $\mathcal{D}_2$ can each operate without the other. This separation provides the controls used in Section~\ref{sec:ablation}.

\section{Experiments and Analysis}\label{sec:exp}

\subsection{Experimental Setup}
\noindent\textbf{Datasets.} RS-STOD~\cite{bai2025rsstod} contains $512\times512$ patches of small vehicles, large vehicles, airplanes, ships, and storage tanks. As published splits vary, we use the released COCO split (1852 training and 463 validation images) and YOLO labels for all models. We select the checkpoint with the highest validation mAP$_{50:95}$ except for YOLO11n and YOLO26n, for which we use the Ultralytics selection. Reporting results on this same split can inflate estimates. Using the final epoch preserves all significance decisions for RS-STOD mAP$_{50:95}$ in \TabRef{tab:main}. VisDrone2019-DET~\cite{zhu2022visdrone} covers ten categories. We use its 6471 training images, retain the checkpoint selected by the training code on 548 validation images, and evaluate on 1610 test-dev images. We remove annotations for ignored regions and the \emph{others} category. We use the Ultralytics evaluator for overall metrics, limiting comparability with official scores.

\noindent\textbf{Metrics.} We report precision (P), recall (R), and mean average precision at intersection over union (IoU) 0.50 (mAP$_{50}$) and across ten IoU thresholds from 0.50 to 0.95 (mAP$_{50:95}$). We average over classes in both cases. We keep up to 300 detections per image. \TabRef{tab:main} and \TabRef{tab:ablation} show percentages as mean $\pm$ standard deviation over seeds 0, 1, and 2, with the highest mean in each accuracy column in bold. We report unadjusted $p$ values from two-sided Welch $t$ tests ($p<0.05$) and note changes after Holm correction within each family of tests (11 baseline and 12 ablation comparisons).

\noindent\textbf{Training.} We train the YOLOv10n variants from COCO weights in Ultralytics 8.1.34 and PyTorch 2.1.2 for 100 epochs on one NVIDIA V100 (16 GB) or A100 (40 GB). Batches contain four $640\times640$ images, with gradient accumulation to a nominal batch size of 64. Initial learning rates are $1.11\times10^{-3}$ for AdamW on RS-STOD and 0.01 for stochastic gradient descent on VisDrone. Both use momentum 0.9, weight decay $5\times10^{-4}$, three warmup epochs, and linear decay to 1\% of the initial rate. All detectors share the same splits, resolution, and augmentations (mosaic, random scaling, translation, horizontal flipping, and changes in hue, saturation, and value).

The $3\times3$ convolution in \eqref{eq:inject} copies the first downsampling convolution in the bottom-up neck path. We initialize $\mathcal{D}_2$ from $\mathcal{D}_3$, initialize C2f in \eqref{eq:u} randomly, and reinitialize the classification layers for the target categories.

\noindent\textbf{Baselines.} We train YOLO11n and YOLO26n from COCO weights in Ultralytics 8.4.174 with the same optimizers, batch size, and schedule. For FBRT-YOLO-N, we use the authors' code and train from scratch for 300 epochs because pretrained weights were unavailable. Other detectors~\cite{jia2026efaf,wang2026geosag,tang2026rarm,liu2026dpsh,sun2025sodyolov10,zhang2026msia,cai2026slyolo} differ in size or training protocol, and we found no implementation links in those papers. We count parameters in millions and floating point operations in billions (GFLOPs) at $640\times640$ with ten VisDrone classes after fusing batch normalization and removing one-to-many training branches where applicable.

\subsection{Comparison With Other Detectors}
\noindent\textbf{RS-STOD.} SFI-YOLO achieves 50.09\% mAP$_{50:95}$ on validation (\TabRef{tab:main}), exceeding YOLOv10n, YOLO11n, and YOLO26n by 4.42, 2.97, and 3.38 percentage points, respectively ($p\leq0.003$). Relative to YOLOv10n, recall improves by 3.35 points and precision by 1.37. SFI-YOLO finds the largest fraction of annotated objects, while YOLO11n has the highest precision. FBRT-YOLO-N achieves 49.70\% mAP$_{50:95}$ with only 0.85 million parameters. Its deficit of 0.39 points is inconclusive ($p=0.406$). At IoU 0.50, SFI-YOLO and FBRT-YOLO-N differ by just 0.01 points ($p=0.971$). The gain over YOLO11n is also inconclusive ($p=0.208$), and the gain of 1.37 points over YOLO26n ($p=0.029$) loses significance after Holm correction.

\noindent\textbf{VisDrone.} SFI-YOLO leads on all four test-dev metrics. Its mAP$_{50:95}$ of 16.72\% exceeds that of YOLOv10n, YOLO11n, YOLO26n, and FBRT-YOLO-N by 1.71, 2.05, 2.20, and 1.13 points, respectively (all $p<0.01$). Precision and recall rise together by 1.97 and 2.62 points over YOLOv10n. The gain in mAP$_{50}$ is 2.71 points, larger than the gain averaged over all ten thresholds. On RS-STOD the ordering reverses, with gains of 3.33 and 4.42 points, respectively. Including stricter overlap thresholds thus widens the margin on RS-STOD and narrows it on VisDrone.

\noindent\textbf{Computational cost.} SFI-YOLO adds 0.16 million parameters to YOLOv10n, yet computation nearly doubles from 6.60 to 13.19 GFLOPs. A convolution at stride~4 applies the same weights at four times as many locations as one at stride~8. Parameter count alone thus understates the cost of the finer grid.

\subsection{Ablation Study}\label{sec:ablation}
\begin{table}[t]
\centering
\caption{Shallow Features, Return Paths, and Prediction Heads on VisDrone Test-Dev}
\label{tab:ablation}
\footnotesize
\setlength{\tabcolsep}{2.1pt}
\begin{tabular*}{\linewidth}{@{\extracolsep{\fill}}lcccccc@{}}
\toprule
Method & $C_2$ & To $P_3$ & $\mathcal{D}_2$ & GFLOPs & mAP$_{50}$ & mAP$_{50:95}$ \\
\midrule
YOLOv10n~\cite{wang2024yolov10} & $\times$ & $\times$ & $\times$ & 6.60 & 27.02$\pm$0.20 & 15.01$\pm$0.12 \\
+SFI & \checkmark & Add & $\times$ & 8.69 & 28.60$\pm$0.14 & 16.06$\pm$0.06 \\
+HRDL & $\times$ & $\times$ & \checkmark & 12.56 & 27.78$\pm$0.16 & 15.57$\pm$0.07 \\
SFI-YOLO (ours) & \checkmark & Add & \checkmark & 13.19 & 29.73$\pm$0.20 & 16.72$\pm$0.06 \\
\midrule
+HRDL w/o C2f & $\times$ & $\times$ & \checkmark & 11.10 & 27.90$\pm$0.11 & 15.55$\pm$0.08 \\
Stride-4 branch & \checkmark & $\times$ & \checkmark & 12.67 & 29.53$\pm$0.14 & 16.51$\pm$0.10 \\
Ultralytics-style P2 & \checkmark & Cat & \checkmark & 13.56 & 29.61$\pm$0.12 & 16.61$\pm$0.13 \\
SFI-YOLO, random $\phi$ & \checkmark & Add & \checkmark & 13.19 & \textbf{29.77$\pm$0.08} & \textbf{16.73$\pm$0.08} \\
\bottomrule
\end{tabular*}

\end{table}

\TabRef{tab:ablation} varies the feature inputs, the return path, and the prediction grid. The $C_2$ column indicates whether the fusion block receives the shallow backbone map. The next column distinguishes residual addition (Add), concatenation followed by C2f (Cat), and no return to $P_3$ ($\times$). The $\mathcal{D}_2$ column denotes prediction at stride~4. All variants retain the three original YOLOv10n heads.

\noindent\textbf{Does a finer grid suffice?}
Without $C_2$ or a return path, +HRDL feeds $\mathrm{Up}(P_3)$ through C2f to $\mathcal{D}_2$. It improves mAP$_{50:95}$ over YOLOv10n by 0.56 points ($p=0.005$). Feeding $\mathrm{Up}(P_3)$ directly to $\mathcal{D}_2$ yields a similar gain of 0.54 points ($p=0.005$). The difference between these variants is small ($p=0.775$). At the same stride and with no return path, supplying $C_2$ to the C2f block raises mAP$_{50:95}$ from 15.57\% to 16.51\% ($p<0.001$). This improvement of 0.94 points brings the total gain of the Stride-4 branch over YOLOv10n to 1.50 points ($p<0.001$). The two branches evaluate exactly the same prediction locations. Their difference therefore reflects the benefit of supplying spatial information from the backbone at a fixed grid density.

\noindent\textbf{What does the fourth head add after injection?} With the original three heads, +SFI improves mAP$_{50:95}$ from 15.01\% to 16.06\% ($p=0.001$) for 2.09 additional GFLOPs. It surpasses +HRDL by 0.49 points ($p<0.001$) while using 3.87 fewer GFLOPs. Adding $\mathcal{D}_2$ to +SFI increases mAP$_{50:95}$ by a further 0.66 points to 16.72\% ($p<0.001$). The fourth head accounts for 4.50 of the 6.59 additional GFLOPs. Thus, +SFI retains 61.4\% of the full gain for 31.7\% of the extra computation. For a limited computation budget, +SFI therefore offers a useful alternative to running the fourth head.

\noindent\textbf{Return path.}
With $C_2$ and $\mathcal{D}_2$ active, mAP$_{50:95}$ reaches 16.51\% without a return path, 16.61\% with the Ultralytics P2 concatenation at the same channel width, and 16.72\% with residual addition. The gain of 0.21 points from addition over no return ($p=0.046$) loses significance after Holm correction. Addition saves 0.37 GFLOPs over concatenation, but the accuracy difference of 0.11 points is inconclusive ($p=0.277$). The comparison of concatenation with no return is also inconclusive ($p=0.383$).

\noindent\textbf{Initialization.}
We reuse one draw from the default PyTorch initialization of $\phi$ across the three runs of the random variant. It reaches 16.73\% mAP$_{50:95}$, only 0.01 points above zero initialization ($p=0.848$). We use zero initialization to preserve the original inputs to the pretrained heads. The three runs share a single random projection and therefore cannot quantify variability across initial projections.

\begin{table}[t]
\centering
\caption{Gains of SFI-YOLO Over YOLOv10n by Object Spacing in Percentage Points}
\label{tab:spacing}
\footnotesize
\setlength{\tabcolsep}{2pt}
\begin{tabular*}{\linewidth}{@{\extracolsep{\fill}}llrrrr@{}}
\toprule
Dataset & Metric & Neighboring & Isolated & Gap & $p$ \\
\midrule
RS-STOD & mAP$_{50:95}$ & 5.37 & 1.29 & \textbf{4.08} & 0.001 \\
VisDrone & mAP$_{50:95}$ & 1.63 & 0.63 & \textbf{1.00} & 0.007 \\
\midrule
RS-STOD & Recall & 6.03 & 4.89 & 1.14 & 0.364 \\
VisDrone & Recall & 4.10 & 4.20 & $-0.10$ & 0.793 \\
\bottomrule
\end{tabular*}
\end{table}

\subsection{Effect of Object Spacing}\label{sec:spacing}
\noindent\textbf{Measuring proximity.} A gap of a few pixels can be large relative to a car but small relative to a ship. For each annotated box $B_i$ of area $A_i$ in an image with two or more objects, we compute the gap to its closest neighbor relative to its own size,
\begin{equation}
    r_i = \frac{\min_{j\ne i} d(B_i,B_j)}{\sqrt{A_i}},
    \label{eq:gap}
\end{equation}
where $j$ ranges over the other boxes in the image regardless of class. The distance $d$ is the shortest gap between the two boxes and equals zero if they touch or overlap. We label an object as neighboring if $r_i\leq0.5$ in \eqref{eq:gap} and classify all remaining objects as isolated. This criterion assigns 60.8\% of RS-STOD validation objects and 70.9\% of VisDrone test-dev objects to the neighboring group.

We compute mAP$_{50:95}$ separately for each group over the classes it contains. We ignore detections matched to the other group and count unmatched detections as false positives in both groups. Each group therefore yields a separate curve of precision versus recall. The overall mAP gain need not equal a weighted average of the two group gains.

\noindent\textbf{Gains by spacing.} \TabRef{tab:spacing} reports the improvement over YOLOv10n within each group. The gap is the gain for neighboring objects minus that for isolated objects. We test this contrast by subtracting the isolated group score from the neighboring group score in each run and comparing the resulting differences between models. Bold marks significant gaps. SFI-YOLO improves mAP$_{50:95}$ in both groups, with an additional advantage for neighboring objects of 4.08 points on RS-STOD and 1.00 point on VisDrone. Even among boxes smaller than $32^2$ pixels in the original image, these gaps reach 4.23 and 0.73 points, respectively (both $p<0.001$). Thus, the difference persists when the comparison excludes medium and large objects.

\noindent\textbf{Robustness to the grouping criterion.} For all object sizes on VisDrone, the corresponding differences are 0.41 points for +SFI ($p=0.098$) and 0.33 points for +HRDL without C2f ($p=0.123$). The four mAP contrasts for SFI-YOLO (two datasets, each evaluated on all objects and on small objects) remain significant after Holm correction over these six tests. In separate checks, changing the cutoff in \eqref{eq:gap} to 0.25 or 1.0 also yields larger gains for neighboring objects on both datasets ($p\leq0.018$).

\noindent\textbf{Recall at a fixed threshold.} We also pool all classes and evaluate recall at confidence $\geq0.25$ and IoU $\geq0.5$. As shown in \TabRef{tab:spacing}, both groups gain recall, but the gap between their gains is statistically inconclusive on each dataset. Average precision (AP) reflects the ranking of detections across confidence thresholds, and mAP$_{50:95}$ also depends on localization at stricter IoU thresholds. For example, on VisDrone the recall gains differ by just 0.10 points, while the mAP gains differ by 1.00 point. Distinguishing changes in confidence ranking from changes in box localization would require a separate error analysis.

\begin{figure}[t]
  \centering
  \includegraphics[width=\linewidth]{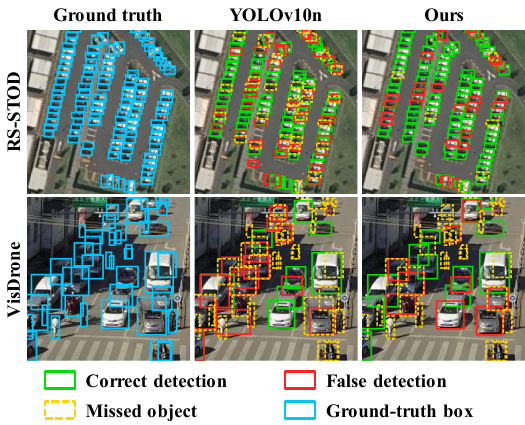}
  \caption{Selected crops from RS-STOD validation (top) and VisDrone validation (bottom). Columns show annotations (cyan), YOLOv10n, and SFI-YOLO. Green, red, and dashed yellow boxes indicate correct detections, false detections, and missed objects, respectively. We match predictions with confidence $\geq0.25$ in descending score order. A correct prediction matches an unassigned box of the same class at IoU $\geq0.5$.}
  \label{fig:vis}
\end{figure}
\noindent\textbf{Qualitative results.} \FigRef{fig:vis} illustrates two validation images selected from those with the largest gains. Counts refer to the full images. On RS-STOD, SFI-YOLO finds 131 objects compared with 102 for YOLOv10n, but false detections also rise from 56 to 60. On VisDrone, correct detections increase from 24 to 33 while false detections fall from 29 to 16. The RS-STOD example illustrates why more false alarms can accompany higher precision. With 29 additional correct detections and four more false alarms, precision in this image rises from 64.6\% to 68.6\%.

\section{Conclusion}
\label{sec:conclusion}
Shallow feature injection improves YOLOv10n on VisDrone by 1.05 mAP$_{50:95}$ points without changing its prediction grids. The fourth head adds 0.66 points but accounts for most of the extra computation. Across both datasets, the full detector improves mAP more for neighboring objects than for isolated objects, while recall gains at a fixed threshold show no significant difference. The ablations cover VisDrone only, and the lead over FBRT-YOLO-N on RS-STOD validation is inconclusive. Future work will test whether restricting prediction at stride~4 to crowded regions preserves these gains on other detectors and datasets.

\section*{Acknowledgment}
The author used ClawsGO Science Agent (Claude Opus 5.5) to check grammar, suggest sentence revisions, verify numerical results, statistical tests, and citations, format tables, and propose ablation experiments and analyses. The tool wrote code for model configuration, training, evaluation, significance testing, complexity measurement, and visualization. ChatGPT (OpenAI) assisted with revising the text and checking the reported comparisons. The author ran all experiments, drew \FigRef{fig:framework}, reviewed the manuscript, and takes full responsibility for its content.
\bibliographystyle{IEEEtran}
\bibliography{IEEEabrv,references}

\begin{thebibliography}{10}
\providecommand{\url}[1]{#1}
\csname url@samestyle\endcsname
\providecommand{\newblock}{\relax}
\providecommand{\bibinfo}[2]{#2}
\providecommand{\BIBentrySTDinterwordspacing}{\spaceskip=0pt\relax}
\providecommand{\BIBentryALTinterwordstretchfactor}{4}
\providecommand{\BIBentryALTinterwordspacing}{\spaceskip=\fontdimen2\font plus
\BIBentryALTinterwordstretchfactor\fontdimen3\font minus
  \fontdimen4\font\relax}
\providecommand{\BIBforeignlanguage}[2]{{%
\expandafter\ifx\csname l@#1\endcsname\relax
\typeout{** WARNING: IEEEtran.bst: No hyphenation pattern has been}%
\typeout{** loaded for the language `#1'. Using the pattern for}%
\typeout{** the default language instead.}%
\else
\language=\csname l@#1\endcsname
\fi
#2}}
\providecommand{\BIBdecl}{\relax}
\BIBdecl

\bibitem{bai2025rsstod}
X.~Bai, X.~Li, J.~Miao, and H.~Shen, ``A front-back view fusion strategy and a
  novel dataset for super tiny object detection in remote sensing imagery,''
  \emph{Knowl.-Based Syst.}, vol. 326, 2025, art. no. 114051.

\bibitem{jia2026efaf}
R.~Jia, X.~Wang, and C.~Guo, ``{EFAF-YOLO}: A novel enhanced framework for
  small-object detection,'' \emph{{IEEE} Geosci. Remote Sens. Lett.}, vol.~23,
  2026, art. no. 6006605.

\bibitem{wang2026geosag}
L.~Wang, X.~Zheng, G.~Zhang, and P.~Jiang, ``{GeoSAG-Det}: Geometry-aware and
  semantic-guided detector for remote sensing small object detection,''
  \emph{{IEEE} Geosci. Remote Sens. Lett.}, vol.~23, 2026, art. no. 6023505.

\bibitem{tang2026rarm}
W.~Tang, X.~Yang, H.~Zhou, and Y.~Liu, ``{RARM-YOLO}: Remote sensing
  small-target detection model enhanced by dual-branch region-aware refinement
  module,'' \emph{{IEEE} Geosci. Remote Sens. Lett.}, vol.~23, 2026, art. no.
  7501105.

\bibitem{liu2026dpsh}
C.~Liu, Y.~He, X.~Zhang, Y.~Wang, Z.~Dong, and H.~Hong, ``{DPSH-YOLO}: An
  efficient detector for capturing local details and global semantics of tiny
  objects,'' \emph{{IEEE} Geosci. Remote Sens. Lett.}, vol.~23, 2026, art. no.
  6008305.

\bibitem{sun2025sodyolov10}
H.~Sun, G.~Yao, S.~Zhu, L.~Zhang, H.~Xu, and J.~Kong, ``{SOD-YOLOv10}: Small
  object detection in remote sensing images based on {YOLOv10},'' \emph{{IEEE}
  Geosci. Remote Sens. Lett.}, vol.~22, 2025, art. no. 8000705.

\bibitem{lin2017fpn}
T.-Y. Lin, P.~Doll{\'a}r, R.~Girshick, K.~He, B.~Hariharan, and S.~Belongie,
  ``Feature pyramid networks for object detection,'' in \emph{Proc. IEEE Conf.
  Comput. Vis. Pattern Recognit. (CVPR)}, 2017, pp. 936--944.

\bibitem{xiao2025fbrt}
Y.~Xiao, T.~Xu, Y.~Xin, and J.~Li, ``{FBRT-YOLO}: Faster and better for
  real-time aerial image detection,'' in \emph{Proc. AAAI Conf. Artif.
  Intell.}, vol.~39, no.~8, 2025, pp. 8673--8681.

\bibitem{zhu2021tph}
X.~Zhu, S.~Lyu, X.~Wang, and Q.~Zhao, ``{TPH-YOLOv5}: Improved {YOLOv5} based
  on transformer prediction head for object detection on drone-captured
  scenarios,'' in \emph{Proc. IEEE/CVF Int. Conf. Comput. Vis. Workshops
  (ICCVW)}, 2021, pp. 2778--2788.

\bibitem{zhang2026msia}
W.~Zhang, X.~Xue, B.~Lu, Y.~Tian, J.~Yang, X.~Zhao, and W.~Wang, ``{MSIA-YOLO}:
  A multi-scale semantic interaction and alignment network for small object
  detection in low-altitude {UAV} remote sensing images,'' \emph{Remote Sens.},
  vol.~18, 2026, art. no. 2210.

\bibitem{cai2026slyolo}
H.~Cai, Y.~Wang, L.~Zhao, and H.~Wang, ``{SL-YOLO}: Scale- and lighting-aware
  object detection for challenging {UAV} imagery,'' \emph{IEEE Access},
  vol.~14, pp. 155\,308--155\,328, 2026.

\bibitem{jocher2023yolov8}
\BIBentryALTinterwordspacing
G.~Jocher, A.~Chaurasia, and J.~Qiu, ``Ultralytics {YOLOv8},'' 2023. [Online].
  Available: \url{https://github.com/ultralytics/ultralytics}
\BIBentrySTDinterwordspacing

\bibitem{zhu2022visdrone}
P.~Zhu, L.~Wen, D.~Du, X.~Bian, H.~Fan, Q.~Hu, and H.~Ling, ``Detection and
  tracking meet drones challenge,'' \emph{{IEEE} Trans. Pattern Anal. Mach.
  Intell.}, vol.~44, no.~11, pp. 7380--7399, 2022.

\bibitem{li2024lrfpn}
H.~Li, R.~Zhang, Y.~Pan, J.~Ren, and F.~Shen, ``{LR-FPN}: Enhancing remote
  sensing object detection with location refined feature pyramid network,'' in
  \emph{Proc. Int. Joint Conf. Neural Netw. (IJCNN)}, 2024, pp. 1--8.

\bibitem{weng2024frequency}
W.~Weng, M.~Wei, J.~Ren, and F.~Shen, ``Enhancing aerial object detection with
  selective frequency interaction network,'' \emph{IEEE Trans. Artif. Intell.},
  vol.~5, no.~12, pp. 6109--6120, 2024.

\bibitem{wang2024yolov10}
A.~Wang, H.~Chen, L.~Liu, K.~Chen, Z.~Lin, J.~Han, and G.~Ding, ``{YOLOv10}:
  Real-time end-to-end object detection,'' in \emph{Proc. Adv. Neural Inf.
  Process. Syst. (NeurIPS)}, vol.~37, 2024, pp. 107\,984--108\,011.

\bibitem{liu2018panet}
S.~Liu, L.~Qi, H.~Qin, J.~Shi, and J.~Jia, ``Path aggregation network for
  instance segmentation,'' in \emph{Proc. IEEE/CVF Conf. Comput. Vis. Pattern
  Recognit. (CVPR)}, 2018, pp. 8759--8768.

\bibitem{zhang2023controlnet}
L.~Zhang, A.~Rao, and M.~Agrawala, ``Adding conditional control to
  text-to-image diffusion models,'' in \emph{Proc. IEEE/CVF Int. Conf. Comput.
  Vis. (ICCV)}, 2023, pp. 3813--3824.

\bibitem{jocher2024yolo11}
\BIBentryALTinterwordspacing
G.~Jocher and J.~Qiu, ``Ultralytics {YOLO11},'' 2024. [Online]. Available:
  \url{https://github.com/ultralytics/ultralytics}
\BIBentrySTDinterwordspacing

\bibitem{jocher2026yolo26}
G.~Jocher, J.~Qiu, M.~Liu, S.~Lyu, F.~C. Akyon, and M.~E. Kalfaoglu,
  ``Ultralytics {YOLO26}: Unified real-time end-to-end vision models,''
  arXiv:2606.03748, 2026.

\end{thebibliography}

\end{document}